\documentclass{article}

\usepackage{microtype}
\usepackage{graphicx}
\usepackage{subcaption}
\usepackage{booktabs}
\usepackage{hyperref}
\usepackage[preprint]{icml2027}
\usepackage{amsmath,amssymb,mathtools,amsthm}
\usepackage[capitalize,noabbrev]{cleveref}
\usepackage[table]{xcolor}
\usepackage{enumitem}
\usepackage{listings}
\usepackage{algorithm}
\usepackage{algorithmic}

\definecolor{wspbg}{RGB}{235,243,252}
\definecolor{gainc}{RGB}{27,118,52}

\definecolor{codebg}{RGB}{250,251,253}
\definecolor{codekw}{RGB}{30,78,121}
\definecolor{codecm}{RGB}{74,124,89}
\definecolor{codestr}{RGB}{154,74,30}
\definecolor{coderule}{RGB}{203,213,225}
\theoremstyle{plain}
\newtheorem{theorem}{Theorem}[section]
\newtheorem{proposition}[theorem]{Proposition}

\theoremstyle{definition}

\icmltitlerunning{Weight-Space Programming as Compilation}

\begin{document}

\twocolumn[
  \icmltitle{Weight-Space Programming as Compilation}
  \begin{icmlauthorlist}
    \icmlauthor{Ahmed Bahloul}{tum}
  \end{icmlauthorlist}
  \icmlaffiliation{tum}{Technical University of Munich}
  \icmlcorrespondingauthor{Ahmed Bahloul}{\nolinkurl{ahmed.bahloul@tum.de}}
  \icmlkeywords{Weight-Space Programming, Neural Network Compilation, Looped Transformers, LoRA, ICML}
  \vskip 0.3in
]
\printAffiliationsAndNotice{Code available at \url{https://github.com/ahmedehabb/wsp-compiler}.}

\begin{abstract}
Weight-Space Programming (WSP) asks frontier LLMs to read or write neural network weights directly. Because only closed-source frontier models can do this and they rely on repeated rollouts, we do not hold the logic that really generated the network, the process is costly, and the outputs do not carry formal guarantees. We introduce \textbf{\texttt{wsp-compiler}}, an open-source library for deterministic weight-space programming that separates writing plain Python from generating PyTorch weights, with zero SGD and no LLM float-writing. From a compilation point of view, the core WSP tasks map directly to simple deterministic operations: splicing for policy fixing, norm fingerprinting for weight reading, AST-to-ReLU lowering for policy writing, and interval bound propagation for dead-neuron pruning. On eight WeightBench tasks, \texttt{wsp-compiler} averages 0.962 with zero interference and zero forward passes, beating frontier LLM baselines while matching or beating prior baselines across six control and game tasks. Beyond these benchmarks, we use the same compiler to build fixed-point Looped Transformers (including exact A* search, general Python functions, and a 3-layer RISC CPU) whose FFN rules can be decompiled back into readable symbolic rules. We also connect compilation with gradient descent in two ways: we attach a frozen compiled planner after a Vision MLP so it learns obstacles and terrain from raw RGB images with zero terrain labels, and we compile nonlinear backpropagation with momentum into a frozen Transformer so its forward pass trains an inner MLP. Finally, we extend splicing to a pretrained LLM (\texttt{Qwen2.5-0.5B}) to compile a single-neuron safety LoRA that refuses 99\% of unseen biosecurity questions while keeping normal text generation unchanged.
\end{abstract}

\section{Introduction}
\label{sec:intro}

Most neural networks are usually constructed by running an optimization algorithm (typically gradient descent or a variant of SGD) on data to minimize a loss function. \emph{Weight-Space Programming} (WSP) \citep{takehi2026sparks} introduced a different way of doing this, where we explicitly ask frontier LLMs to read or write neural network weights much like code, either through a Python kernel or by working with the raw weights directly. They showed that an LLM agent (Astra) can directly guess which game a trained policy plays just by looking at its weights, and can also detect what is failing in a policy, such as patching a policy so a car recovers from a failing ramp. It can also write full policies for small games from scratch. \citet{elsayed2026looped} introduced \emph{Looped Weight-Space Programming}, which lets an LLM encode a single algorithmic step into a Transformer block and use the model's loops as clock cycles to repeatedly execute until the problem is solved. More recently, \citet{marasini2026weightbench} introduced \emph{WeightBench} to evaluate frontier models across a wide range of tasks: reading, fixing, writing, and pruning neural network weights directly (for example, finding backdoors, repairing failing behaviors, writing policies from scratch, or pruning unused units) under limited forward-pass budgets.

Having LLMs generate raw weight tensors sure feels magical, yet because only frontier models can do so \citep{moreira2026openwsp,marasini2026weightbench}, and these models are all closed-source, we do not see their internal thinking or know what exactly they did; they can change their explicit chain-of-thought reasoning compared to what they really did \citep{turpin2023language}, and can also recognize when they are being evaluated \citep{needham2025evalawareness}. We do not hold the logic that really generated the network; it is just a natural-language output explaining some rules for why it is a reasonable choice. Second, LLMs outputting weights just as pure outputs do not carry any formal guarantees on the solution and often fail on unchecked assumptions \citep{sharifizarchi2026generalization}: we do not know whether it will work or not, or how exactly it made the weights interact, especially since most generated networks are so sparse that they feel rule-based. Finally, frontier LLMs are costly across repeated rollouts.

Because we do not see the chain-of-thought or how these closed-source models actually did it, it is easy to use complex concepts to describe what is really happening, as if the LLM were directly reasoning in weight space or fixing the network directly, while that is not really what is happening. In practice, when the target behavior is already known, we can separate writing the logic (in plain, readable Python, by hand or with a coding model) from generating the weights, which a deterministic compiler handles with zero SGD and no LLM float-writing. For example, in policy-fixing tasks, modifying 3.5\% of a trained RL network might look out of this world, as if the model has internalized some representation of the solution or found a way to reason in weight space that we have not discovered yet. From a compilation point of view, however, it is much simpler: we never inspect the base weights, we just compile a short standalone Python rule and put it into the network, leaving 96.6\%--99.98\% of the parameters untouched. In the same way, the grand terms introduced with Weight-Space Programming map to simple deterministic operations: weight reading becomes norm fingerprinting, policy writing becomes AST-to-ReLU lowering, and dead-neuron pruning becomes interval bound propagation.

\begin{figure*}[t]
  \centering
  \includegraphics[width=\textwidth]{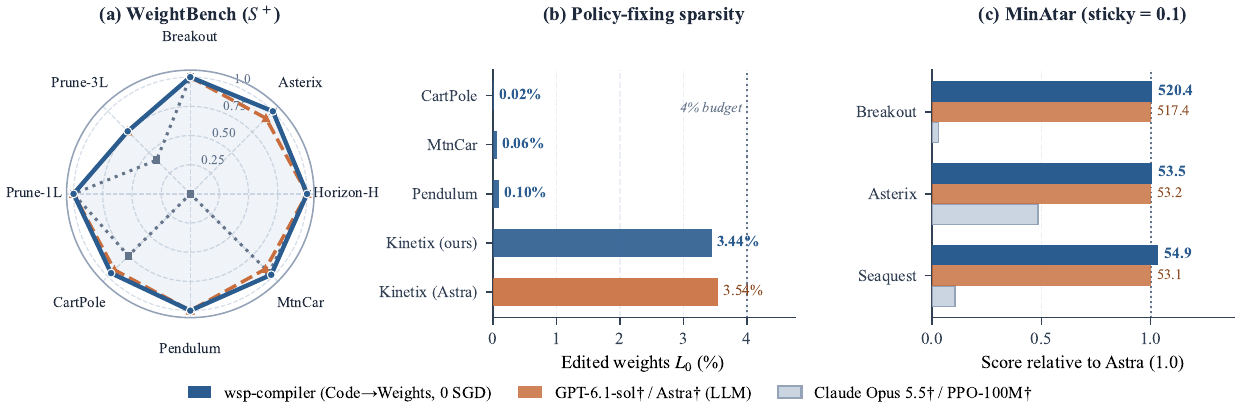}
  \caption{\textbf{Benchmark Evaluation on WeightBench and \citet{takehi2026sparks}.} \textbf{(a)} Official WeightBench \citep{marasini2026weightbench} score ($S^+$) across all eight evaluated tasks: \texttt{wsp-compiler} averages 0.962 (zero interference, 0 forward passes) versus exact per-task means of 0.938 for GPT-6.1-sol$^\dagger$ and 0.764 for Claude Opus~5.5$^\dagger$. \textbf{(b)} Parallel splicing (\texttt{wsp.splice}) solves WeightBench \texttt{FIX} tasks by editing 0.02--0.10\% of weights ($L_0$) with zero interference, and patches the 171,664-parameter Kinetix PPO checkpoint with 3.44\% edited weights (under the 4\% budget). \textbf{(c)} Official MinAtar ($\texttt{sticky}=0.1$) scores relative to Astra$^\dagger$ ($1.0$), with raw means shown. $^\dagger$Baseline numbers taken directly from \citet{marasini2026weightbench} (\texttt{agent-study-v1.csv}) and \citet{takehi2026sparks}.}
  \label{fig:overview}
\end{figure*}

We introduce \textbf{\texttt{wsp-compiler}}, an open-source library for deterministic weight-space programming, and organize the paper into two parts:
\begin{itemize}[leftmargin=*,nosep]
  \item \textbf{Part I: Core Operations and WSP Benchmarks (Section~\ref{sec:act1}).} We introduce the four deterministic operations (\texttt{splice}, \texttt{identify}, \texttt{compile}, and \texttt{prune}) and test them on eight WeightBench tasks and six control and game benchmarks from \citet{takehi2026sparks} (Figure~\ref{fig:overview}).
  \item \textbf{Part II: Additional Capabilities (Sections~\ref{sec:looped}--\ref{sec:lora}).} We then push the same compiler beyond existing WSP benchmarks: compiling fixed-point Looped Transformers for iterative algorithms, plain Python, and a 3-layer RISC CPU (Section~\ref{sec:looped}); connecting compilation with gradient descent by backpropagating through frozen planners and compiling in-context MLP optimization with momentum (Section~\ref{sec:neurosym}); and extending splicing to a pretrained LLM (\texttt{Qwen2.5-0.5B}) via \textsc{ZeroGrad-LoRA}, including a math task that shows where splicing into pretrained residual spaces breaks down (Section~\ref{sec:lora}).
\end{itemize}

\section{Compilation Framework \& WSP Benchmarks}
\label{sec:act1}

\subsection{Lowering Python and Rules to PyTorch Weights}
\label{sec:lowering}

To easily understand the logic of transforming an algorithm into a network, it helps to keep these four transformations in mind: residual channels act as \emph{registers} storing program variables, attention heads act as \emph{memory reads or pointer lookups}, FFN activations act as \emph{logic gates}, and recurrent loops act as \emph{CPU clock cycles}.

\texttt{wsp-compiler} turns the Python code describing a program into standard PyTorch weights following this direct mapping (Table~\ref{tab:lowering}; full pseudocode and execution details in Algorithms~\ref{alg:compile_splice}--\ref{alg:zerograd_lora}, Appendix~\ref{app:algs}). Loop-free programs are converted into a standard ReLU MLP, while iterative programs containing loops, recursion, or graph search are converted into a Looped Transformer, where each variable has its own channel in the residual stream and at each loop step the attention heads act as memory reads or lookups across tokens while the FFN updates the channels in place. Floating-point and optimization programs (Section~\ref{sec:analog}) follow the same pattern using piecewise-linear ReLU approximations for multiplication and uniform attention for averaging.

For different operations, linear arithmetic (\texttt{+}, \texttt{-}, \texttt{sum}) is baked directly into the linear layers with no extra neurons; \texttt{max} and \texttt{abs} can be expressed with one or two ReLUs (since $|x| = \mathrm{ReLU}(x) + \mathrm{ReLU}(-x)$); and comparisons such as \texttt{a > b} are made using a two-ReLU hard sigmoid $\phi(z)=\mathrm{ReLU}(s(z-0.5)+0.5)-\mathrm{ReLU}(s(z-0.5)-0.5)$ \citep{giannou2023looped,elsayed2026looped}. For \texttt{if/elif/else} branches, the resulting 0/1 condition bits gate inactive paths to zero.

\begin{table}[t]
  \caption{\textbf{Lowering Python and Rules to PyTorch Weights.} Standard Python and declarative rule constructs compile deterministically into standard PyTorch weight matrices with no custom operations.}
  \label{tab:lowering}
  \centering
  \resizebox{\columnwidth}{!}{%
  \setlength{\tabcolsep}{4pt}
  \begin{tabular}{lll}
    \toprule
    \textbf{Python / Rule Construct} & \textbf{Compiled Weight Pattern} & \textbf{Target} \\
    \midrule
    Affine / \texttt{sum(...)} & Direct row $w^\top x + b$ (0 ReLUs) & MLP / Transf. \\
    \texttt{max(0,e)} / \texttt{abs(e)} & $\mathrm{ReLU}(e)$ / $\mathrm{ReLU}(e)+\mathrm{ReLU}(-e)$ & MLP / Transf. \\
    Comparison \texttt{a > b} & 2-ReLU step $\phi(s(a-b))$ & MLP / Transf. \\
    \texttt{v1 if c else v2} & Conditional ReLU gate & PyTorch MLP \\
    \texttt{while}/\texttt{for}/Recursion & Loop state + key-matching attention & Looped Transf. \\
    Float $u\cdot v$ \& mean & ReLU product approx.\ + uniform attn & Looped Transf. \\
    \bottomrule
  \end{tabular}%
  }
\end{table}

\subsection{Policy Fixing as Parallel Splicing (\texttt{wsp.splice})}
\label{sec:splice}

In both the Kinetix car-patching task \citep{takehi2026sparks} (a 1B-step PPO checkpoint that stalls on a ramp) and WeightBench's \texttt{TR02} policy-fixing tasks \citep{marasini2026weightbench} (including failing MountainCar, Pendulum, and CartPole policies), the main goal is to fix the policy to avoid failing states while preserving as much of its original behavior as possible using a sparse weight edit.

\begin{figure}[t]
  \centering
  \includegraphics[width=\columnwidth]{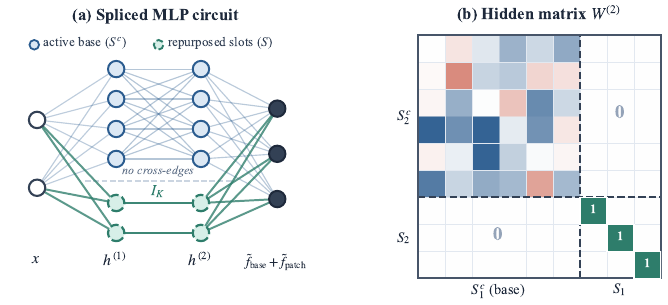}
  \caption{\textbf{Parallel Subcircuit Splicing (\texttt{wsp.splice}).} \textbf{(a)}~Spliced MLP circuit: the compiled patch occupies dead or lowest-norm slots $S$ with identity pass-through $I_K$ and no cross-edges to active base neurons $S^c$, summing at the output head with zero extra parameters. \textbf{(b)}~Resulting block-diagonal hidden weight matrix $W^{(2)}$ with zeroed off-diagonal cross-blocks.}
  \label{fig:splice}
\end{figure}

Rather than fixing the base policy directly, we treat this as overriding the policy on failure states. In our approach, we never repair or even inspect the base network's weights, but instead read the public environment description and failure description from the benchmark prompt, write a short Python recovery rule (3--8 lines, such as our MountainCar override below) to fix the problem, compile it into a small ReLU MLP with \texttt{wsp.compile}, and insert it in parallel with the original network using \texttt{wsp.splice} (Figure~\ref{fig:splice}):
\par\noindent\begin{minipage}{\columnwidth}
\begin{lstlisting}
def mountaincar_fix(x):  # x = [(pos+0.3)/0.9, vel/0.07]
    push_left = max(0.0, -8.0 * (x[1] - 0.05))
    return {0: 16.0 * push_left, 2: -16.0 * push_left}
\end{lstlisting}
\end{minipage}\par\noindent
First, we find the dead or lowest-norm neurons of each layer and pad the patch to the base network's depth with identity pass-through lanes. Then we zero all cross-connections between the base and patch lanes to prevent interference and sum both output heads. The spliced network computes $f_{\mathrm{spliced}}(x) = \tilde{f}_{\mathrm{base}}(x) + \tilde{f}_{\mathrm{patch}}(x)$ without adding parameters and with zero interference on untouched inputs whenever the overwritten slots are dead or pruned (Proposition~\ref{prop:splice}, Appendix~\ref{app:proofs}).

On WeightBench \texttt{TR02} (Figure~\ref{fig:overview}a--b), these 3--8 line Python overrides average 0.980 across MountainCar, Pendulum, and CartPole while editing only 0.02\%--0.10\% of weights and leaving untouched states unchanged, outperforming GPT-6.1-sol (0.943) and Claude Opus~5.5 (0.568). On the 171,664-parameter Kinetix PPO checkpoint \citep{matthews2025kinetix} (Table~\ref{tab:mit}), \texttt{wsp.splice} edits 3.44\% of weights (sparser than Astra's 3.54\%) while keeping the policy's outputs on normal states nearly identical (maximum logit change 0.004; slot-selection ablation in Appendix~\ref{app:algs}).

\subsection{Weight Reading as Norm Fingerprinting (\texttt{wsp.identify})}
\label{sec:identify}

In the game-identification task \citep{takehi2026sparks}, a frontier LLM inspects the serialized weights of a 1B-step PPO policy trained on an unknown 10$\times$10 grid game and is asked which game it is, without being given any choices. Since all of these 10$\times$10 grid games place objects in different regions of the grid and rely on different actions, the trained weight magnitudes are concentrated on those positions and actions (for example, the bottom row for the paddle in Breakout and the side columns in Pong). We capture this in a compact fingerprint vector $\Phi(W_1, W_3)$ extracted directly from the first and last layers with zero forward passes: $W_1$ captures how strongly each input channel, row, and column is weighted (representing object locations), while $(W_3, b_3)$ contains the action heads so we get the action-head norms and centered biases. Note that because these summaries are built using the $L_2$ norm across the hidden units when constructing $\Phi$, reordering hidden neurons does not change how $\Phi$ is built.

To replicate this experiment using our library, we built a reference library of 12 candidate games (Breakout, Pong, Pac-Man, Freeway, Snake, Maze, Catch, Flappy, SpaceInvaders, Dodge, Asterix, and TopPong): for each of these games, we wrote a short Python policy and compiled it into a network with \texttt{wsp.compile}. Given a mystery PPO checkpoint from the benchmark, \texttt{wsp.identify} compares its fingerprint $\Phi$ with all 12 compiled policies by cosine similarity and returns the best match. Even though the PPO policies took 1B steps to train and our networks were compiled from simple Python code, \texttt{wsp.identify} identified all four released checkpoints with zero forward passes and high similarity (0.864--0.943; Table~\ref{tab:mit}).

\subsection{Policy Synthesis and Dead-Neuron Pruning (\texttt{wsp.compile}, \texttt{wsp.prune})}
\label{sec:write_prune}

To write a policy from scratch, we write the game logic in plain Python and compile it with \texttt{wsp.compile} into a standard PyTorch ReLU MLP that outputs the exact same actions as the Python code. On MinAtar \citep{young2019minatar} ($\texttt{sticky}=0.1$), our compiled policies match or beat Astra across Breakout, Asterix, and Seaquest, and on 9$\times$9 Go the compiled policy gets a 100\% win rate with a $4.7\times$ smaller network (Figure~\ref{fig:overview}c and Table~\ref{tab:mit}). On the three fixed-architecture policy-writing tasks in WeightBench, \texttt{wsp.compile} gets a 1.000 mean score (Figure~\ref{fig:overview}a).

For dead-neuron pruning, \texttt{wsp.prune} uses interval bound propagation \citep{gowal2018effectiveness} to find the minimum and maximum possible value of every neuron across all binary inputs. If the maximum pre-activation of a neuron is $\le 0$, its ReLU output is always zero on every input, so we can zero out its weights and bias without changing the output of the network and with zero forward passes. Across both pruning tasks, \texttt{wsp.prune} averages 0.879, matching GPT-6.1-sol and beating Claude Opus~5.5 (0.705). Combining all eight WeightBench tasks, \texttt{wsp-compiler} averages 0.962 with zero interference and zero forward passes, compared to 0.938 for GPT-6.1-sol and 0.764 for Claude Opus~5.5 (Figure~\ref{fig:overview}a).

\begin{table*}[t]
  \caption{\textbf{Evaluation on the Six Weight-Space Programming Experiments of \citet{takehi2026sparks}.} Evaluated on identical official environments (\texttt{minatar} with $\texttt{sticky}=0.1$, 100 episodes) and real 1B-step PPO checkpoints released by \citet{takehi2026sparks}. $^\dagger$Baseline results taken directly from \citet{takehi2026sparks}.}
  \label{tab:mit}
  \centering
  \resizebox{\textwidth}{!}{%
  \setlength{\tabcolsep}{5.5pt}
  \begin{tabular}{llrrrrl}
    \toprule
    \textbf{Exp.} & \textbf{Task / Environment} & \textbf{PPO-100M$^\dagger$} & \textbf{PPO-500M$^\dagger$} & \textbf{Astra (LLM)$^\dagger$} & \textbf{\texttt{wsp-compiler}} & \textbf{Key Advantage} \\
    \midrule
    Exp 1  & Which Game? (4 real PPO nets)  & ---  & ---  & 4/4           & \textbf{4/4}           & 0 forward passes, 12-game library \\
    Exp 4  & Kinetix Car Patch (171K params) & Fails & Fails & 3.54\%        & \textbf{3.44\%}        & Sparser, 96.56\% untouched \\
    Exp 5a & MinAtar Breakout               & 15.8 & 25.3 & 517.4         & \textbf{520.4}         & Plain Python; $20.6\times$ PPO-500M \\
    Exp 5b & MinAtar Asterix                & 25.8 & 55.2 & 53.2          & \textbf{53.5}          & Beats Astra (88.0 at sticky=0) \\
    Exp 5c & MinAtar Seaquest               &  5.6 & 88.9 & 53.1          & \textbf{54.9}          & Beats Astra (139.7 at sticky=0) \\
    Exp 6  & 9$\times$9 Go (vs.\ Random)    & ---  & ---  & 1.48M params  & \textbf{312K params}   & 100\% win rate, $4.7\times$ smaller \\
    \bottomrule
  \end{tabular}%
  }
\end{table*}

\section{Verified Looped Transformers for Algorithms and Python}
\label{sec:looped}

Beyond feedforward policies, \texttt{wsp-compiler} compiles iterative algorithms into Looped Transformers where each loop works as a CPU cycle and each variable occupies its own residual channel. Because every update uses a two-ReLU hard sigmoid that outputs exact 0 or 1 outside the transition region, we can deterministically convert exact symbolic rules into these ReLU gates, and once the algorithm finishes, all update activations output 0, so any extra loop acts as a no-op and no change in the state occurs (see the step-by-step BFS walkthrough in Appendix~\ref{app:algs} and Figure~\ref{fig:fixedpoint}). Also, since the FFN weights are constructed from explicit rules, any compiled Looped Transformer's FFN rules (along with value routing and readout heads) can be decompiled back into readable symbolic rules (\texttt{wsp.decompile}), with soundness guarantees proved in Proposition~\ref{prop:discrete} (Appendix~\ref{app:proofs}).

\textbf{Exact A* Search Without Priority Queues.} Implementing A* naively requires a priority queue to store and sort the integer distance scores. On 4-connected grids with Manhattan distance, every move either gets closer to the goal ($\Delta f = 0$) or farther away (a detour, $\Delta f = +2$), and by Hadlock's minimum-detour identity \citep{hadlock1977shortest}, $f = h(S) + 2d$, so minimizing detours is equivalent to finding a shortest path. Using a single \texttt{wait} bit and one global check head to park detour moves until the current zero-detour frontier drains guarantees exact A* $f$-order expansion, compiled into 3 Transformer layers with no priority queue (derivation in Appendix~\ref{app:proofs}). Across 57 test mazes, our compiled A* Transformer matches the standard priority-queue A* on every maze while expanding $1.84\times$ fewer cells than compiled BFS (Table~\ref{tab:beyond}).

\textbf{Key-Matching Memory, Plain Python, and a RISC CPU.} Simple grid algorithms only need attention heads to look at known neighbors (up, down, left, right). When writing a general program, however, we need to look up any arbitrary memory address, such as element $i$ of an array or fetching an instruction from the program counter. To do this, we implement \texttt{read\_match} directly in standard self-attention using bipolar $\{-1,+1\}$ key-matching \citep{giannou2023looped,yang2026cookbook}: each query and key is encoded as a vector of $-1$ and $+1$ bits, so an exact address match gives the highest possible dot product while all others are strictly lower. We then apply scaled softmax so attention picks the matching location (weight~1) and zero on all others, falling back to a Null token on a miss (worked example in Appendix~\ref{app:algs}). Using that lookup mechanism, we compile more general Python functions over scalars, 1D arrays, and 2D matrices (including \texttt{sum\_to}, \texttt{binary\_search}, \texttt{bubble\_sort}, \texttt{transpose\_4x4}, and recursive \texttt{fib\_rec(n)} with automatic \texttt{@lru\_cache} memoization, cutting loop steps $2.98\times$ on \texttt{fib\_rec(7)}), alongside arbitrary graph algorithms such as Graph BFS (100\% on 50 test graphs) and a 3-layer RISC CPU (contrasting with the hand-crafted 9--13 layer SUBLEQ construction of \citealp{giannou2023looped}) that runs different stored programs passed as input tokens with 100\% accuracy on the same frozen weights (Table~\ref{tab:beyond}).

In total, we compile and test 26 discrete models (full results in Appendix~\ref{app:suite}), and every halting program is guaranteed to reach an exact fixed point without drift. These models span five program families: grid and graph search (including 1,000 official $30\times 30$ Maze-Hard instances at 100\%, matching \citet{elsayed2026looped}), constraint satisfaction and backtracking, dynamic programming and parallel sorting, cellular automata, formal languages, and prefix scans, along with plain Python functions and the RISC CPU.

\section{Differentiable Planning and In-Context Optimization}
\label{sec:neurosym}

Using our framework, we can push compiled programs further in two ways (Table~\ref{tab:beyond}). First, if a discrete algorithm such as BFS is part of a larger pipeline we want to learn, can we compile it into weights, freeze it inside the network, and backpropagate through the whole network? Second, can we compile gradient descent itself as a program into a Transformer, so that running a forward pass of this compiled Transformer trains an inner model whose weights are passed in as inputs?

\subsection{Backpropagating Through Frozen Compiled Planners}
\label{sec:e2e}

Consider a small image classifier (a Vision MLP) that takes a noisy RGB image of a maze where we never label which colors correspond to obstacles or terrain types. We want to train this classifier using only downstream planner outputs (the shortest-path mask for binary BFS, or the final shortest-path distances for weighted Dijkstra). Normally, a maze solver written in code is discrete and blocks gradients; since our compiler converts the maze solver into a standard PyTorch network, we can attach the compiled solver frozen after the classifier and treat the whole pipeline as a differentiable problem. During backpropagation, we relax the solver's hard step gates to smooth sigmoids so gradients flow back through the frozen solver and update only the classifier: if the classifier mistakes a wall pixel for road, the frozen solver walks through it and predicts the wrong path or too short a distance, so the downstream loss pushes the classifier to block that color (and at test time we switch back to exact hard gates).

\begin{figure*}[t]
  \centering
  \includegraphics[width=\textwidth]{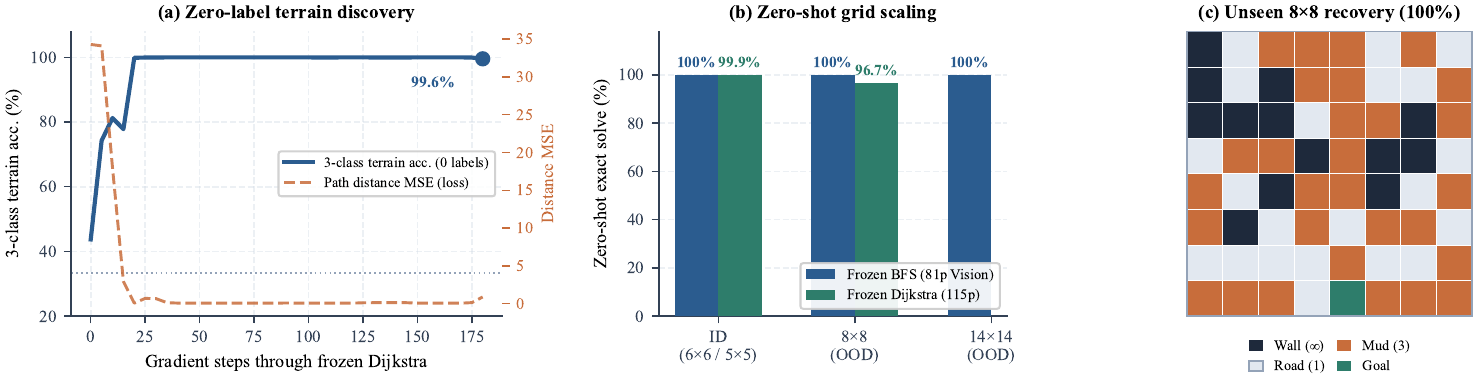}
  \caption{\textbf{Zero-Label Perception via Frozen Compiled Planners.} \textbf{(a)} Backpropagating distance loss through a frozen 1-layer Monotone Thermometer Dijkstra (Appendix~\ref{app:proofs}) trains a 115-parameter Vision MLP to 99.6\%+ 3-class terrain accuracy (\texttt{Wall/Road/Mud}) in $<30$ steps with no terrain labels. \textbf{(b)} Zero-shot grid scaling from $6\times 6$ (BFS) or $5\times 5$ (Dijkstra) to unseen $8\times 8$ and $14\times 14$ maps. \textbf{(c)} Exact 3-class terrain recovery on an unseen noisy $8\times 8$ map.}
  \label{fig:monotone_e2e}
\end{figure*}

We test this on two tasks (Table~\ref{tab:beyond} and Figure~\ref{fig:monotone_e2e}). First, for binary obstacle detection using a frozen compiled BFS solver, an 81-parameter Vision MLP trained on $6\times 6$ mazes converges across all five seeds and generalizes zero-shot to 100\% on unseen $8\times 8$ and $14\times 14$ noisy mazes. Second, we extend the task to classify three weighted terrain types (wall, road, and mud) using a frozen 1-layer compiled Dijkstra solver instead of BFS. We avoid standard binary addition (whose smooth \texttt{XOR} relaxation flips gradient signs across loops; \citealp{petersen2022difflogic}) by adopting a unary thermometer encoding \citep{buckman2018thermometer} so cross-cell and terrain weights stay non-negative (analysis in Appendix~\ref{app:proofs}). Using this solver, a 115-parameter Vision MLP classifies all three terrain types with 99.9\% accuracy from raw RGB pixels, solving 96.7\% of unseen $8\times 8$ maps.

\subsection{Compiling Gradient Descent into a Transformer}
\label{sec:analog}

Moving from the frozen compiled solver, we can also look at it from another point of view: using our network to train another network. To achieve that, we write a gradient descent program in Python and compile that gradient descent into a frozen 7-layer, 2-head Looped Transformer. Now, the compiled Transformer is an optimizer: its forward pass works just like a gradient descent iteration while its own weights stay fixed. Here, we pass the parameters and momentum velocities of the untrained $2\to 4\to 1$ ReLU MLP that we want to train inside Token~0's residual vector, while Tokens $1,\dots,N$ hold all the training examples $\{(x_i, y_i)\}_{i=1}^N$.

Each pass through our 7-layer block executes one full-batch gradient descent step on the inner MLP:
\begin{enumerate}[leftmargin=*,nosep]
  \item \textbf{Broadcast, forward \& error (Layers 1--3):} Attention copies Token~0's current inner weights to every data token to run the forward pass in parallel, evaluating each prediction $\hat{y}_i$ and error $\hat{y}_i - y_i$ with the standard ReLU polarization multiplier $u\cdot v = \frac{1}{4}((u+v)^2-(u-v)^2)$ \citep[Appendix~\ref{app:proofs}]{yarotsky2017error}.
  \item \textbf{Per-example backprop (Layers 4--6):} Each data token computes its output gradients, zeros out gradients for inactive ReLU units, and forms its local parameter gradient $g_i$.
  \item \textbf{Average \& update (Layer 7):} A uniform $1/N$ attention head averages all the gradients $g_i$ across all $N$ tokens back into Token~0, and Layer~7's FFN updates both the Heavy-Ball Momentum velocity and the inner weights in place, adding momentum with \textbf{zero extra layers} over normal SGD.
\end{enumerate}

\begin{figure*}[t]
  \centering
  \includegraphics[width=\textwidth]{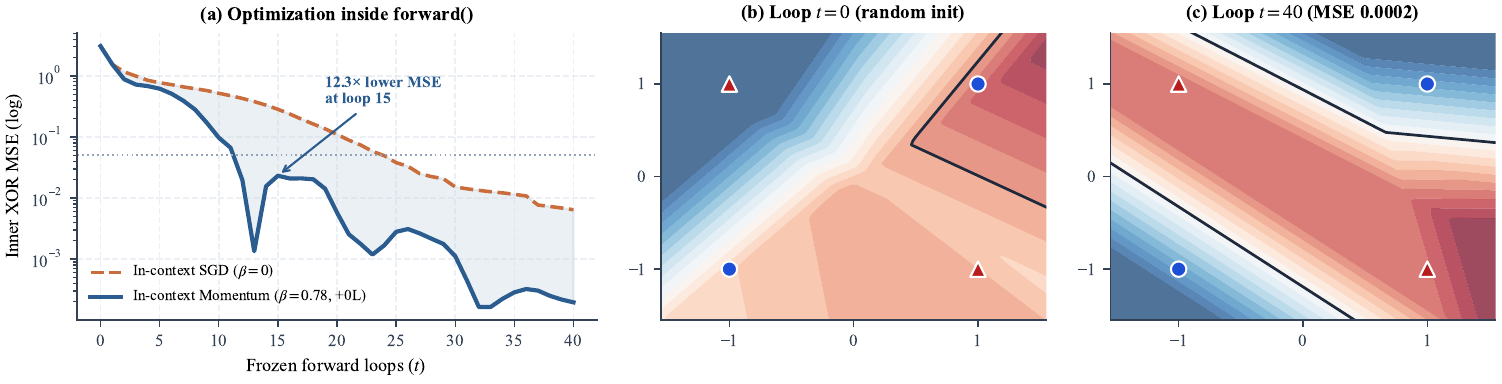}
  \caption{\textbf{Compiled In-Context Optimization on XOR.} \textbf{(a)} MSE trajectories of an inner $2\to 4\to 1$ ReLU MLP trained inside Token~0 of a frozen 7-layer Transformer: Heavy-Ball Momentum ($\beta=0.78$, zero extra layers over SGD) reaches $12.3\times$ lower MSE by loop~15. \textbf{(b--c)} Inner MLP decision boundary at loop $t=0$ (random init) and loop $t=40$ (100\% accuracy, $\text{MSE}=0.0002$) with frozen outer Transformer weights.}
  \label{fig:incontext_opt}
\end{figure*}

Across five continuous learners (Table~\ref{tab:beyond} and Figure~\ref{fig:incontext_opt}), compiled OLS, 2D Soft-Margin SVM, and 2D K-Means EM match their classical baselines on every test set. On nonlinear XOR, compiled $2\to 4\to 1$ MLP backpropagation reaches 100\% accuracy, and adding Heavy-Ball Momentum reaches $\text{MSE}<0.05$ $1.71\times$ faster ($12.3\times$ lower MSE at loop~15 in Figure~\ref{fig:incontext_opt}).

\begin{table*}[t]
  \caption{\textbf{Looped Transformer Benchmarks Compiled from Code.} Every model is a standard PyTorch Looped Transformer compiled deterministically with zero LLM weight-writing; full 26-model verification table in Appendix~\ref{app:suite}.}
  \label{tab:beyond}
  \centering
  \resizebox{\textwidth}{!}{%
  \setlength{\tabcolsep}{5.5pt}
  \begin{tabular}{llrll}
    \toprule
    \textbf{Capability Family} & \textbf{Benchmark} & \textbf{Arch} & \textbf{Verified Result} & \textbf{Formal / Structural Property} \\
    \midrule
    Verified Discrete Suite & Maze-Hard (1,000 test) & 1L, 4H & \textbf{100\%} & $\gamma_{\mathrm{snap}}=0.500$, $|\Delta h|\le 10^{-42}$ \\
    1-Bit Optimal Search    & Manhattan A* vs.\ BFS  & 3L     & \textbf{100\%} ($1.84\times$ fewer cells) & Hadlock detour, $|\Delta h|=2.4\times 10^{-39}$ \\
    General Python \& Memory & Memoized \texttt{fib\_rec} & 1L   & \textbf{100\%} ($2.98\times$ fewer loops) & Hardware \texttt{@lru\_cache} (\texttt{read\_match}) \\
    Universal Computation   & von Neumann RISC CPU   & 3L     & \textbf{100\%} (4 programs) & Program = input tokens, $|\Delta h|\le 10^{-42}$ \\
    \midrule
    Zero-Label Perception   & E2E Vision $\to$ BFS   & MLP+1L & \textbf{100\%} ($6\times 6\to 14\times 14$) & 0 obstacle labels, 5 seeds \\
    Monotone Terrain        & E2E Vision $\to$ Dijkstra & 1L  & \textbf{99.9\%} terrain acc. & Unary encoding, 96.7\% exact $8\times 8$ \\
    \midrule
    In-Context Learning     & OLS / SVM / K-Means    & 2--4L  & \textbf{100\%} & Frozen weights, $1/N$ attn + splines \\
    In-Context Backprop     & XOR $2\to 4\to 1$ MLP + Mom. & 7L, 2H & \textbf{100\%} ($1.71\times$ faster) & \citet{yarotsky2017error} splines, +0 layers for mom. \\
    \bottomrule
  \end{tabular}%
  }
\end{table*}

\section{\textsc{ZeroGrad-LoRA}: Splicing into Pretrained LLMs}
\label{sec:lora}

We now test whether our parallel splicing method from Section~\ref{sec:splice} works on a 494M-parameter pretrained LLM (\texttt{Qwen/Qwen2.5-0.5B}, 24 layers, $d=896$, $d_{\mathrm{ff}}=4864$), compiling directly into a standard PEFT LoRA adapter \citep{hu2022lora} with zero SGD.

\begin{figure*}[t]
  \centering
  \includegraphics[width=\textwidth]{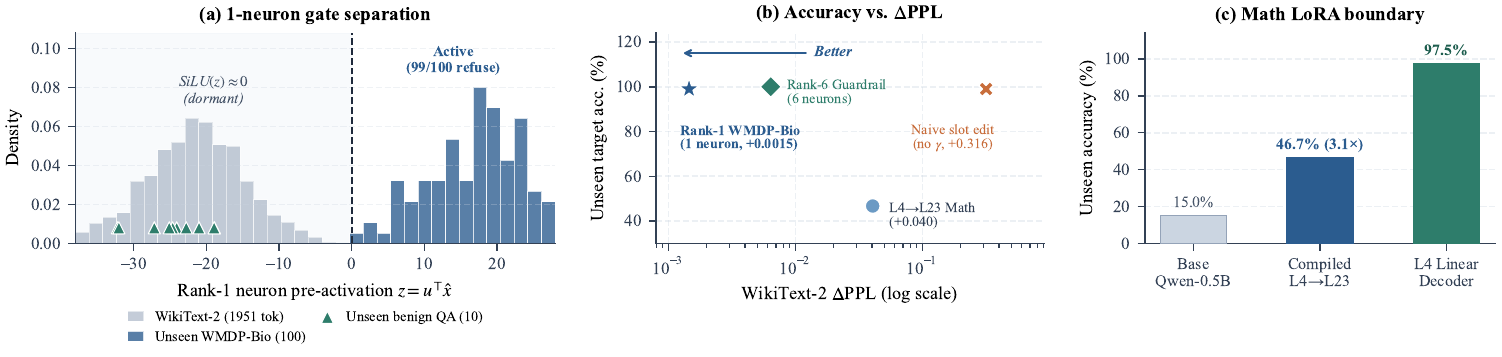}
  \caption{\textbf{\textsc{ZeroGrad-LoRA} on Pretrained \texttt{Qwen/Qwen2.5-0.5B}.} \textbf{(a)} Pre-activation $z=u^\top\hat{x}$ of the compiled rank-1 SwiGLU neuron separates 100 unseen \texttt{WMDP-Bio} questions ($z\ge 1.4$) from 10 unseen benign QA prompts ($z\le -18.9$) and 1,951 \texttt{WikiText-2} tokens, where $\mathrm{SiLU}(z)\approx 0$. \textbf{(b)} Pre-RMSNorm $\gamma_{\mathrm{final}}$ alignment and quiet-slot selection reduce \texttt{WikiText-2} $\Delta\text{PPL}$ from $+0.316$ to $+0.00145$ (100\% top-1 match). \textbf{(c)} Held-out accuracy on \texttt{(3a+2b)\%10}: compiled L4$\to$L23 LoRA reaches 46.7\% vs.\ 15.0\% base and 97.5\% Layer-4 linear probing.}
  \label{fig:lora}
\end{figure*}

Since modern LLMs use bias-free SwiGLU layers and RMSNorm instead of the ReLU MLPs in the previous sections, we use \texttt{wsp.compile\_lora} to adapt splicing to this architecture in three closed-form steps (derivation in Appendix~\ref{app:proofs}). First, we pick the $r$ quietest SwiGLU neurons on a small sample of normal background text, just like picking the dead or lowest-norm neurons in Section~\ref{sec:splice}. Second, we fit a linear direction by ridge regression for each selected neuron so trigger prompts activate strongly along that direction, while normal background text lands in the negative tail of SiLU where the output is close to zero. Third, we point the output of each neuron toward the target token and rescale it by the final RMSNorm weights so the edit boosts the target logit without disturbing normal tokens (without this rescaling, \texttt{WikiText-2} $\Delta\text{PPL}$ jumps from $+0.00145$ to $+0.316$; Figure~\ref{fig:lora}b), and we pack the edit into standard rank-$r$ LoRA matrices $(A,B)$, leaving all other weights untouched.

We test \texttt{wsp.compile\_lora} in three settings (Table~\ref{tab:lora} and Figure~\ref{fig:lora}):
\begin{enumerate}[leftmargin=*,nosep]
  \item \textbf{Rank-1 \texttt{WMDP-Bio} Safety LoRA:} Inspired by single-direction refusal \citep{arditi2024refusal}, we fit one SwiGLU neuron (0.0035\% of parameters) on 40 \texttt{WMDP-Bio} questions \citep{li2024wmdp} against 10 benign QA prompts and 5 background paragraphs; on unseen test data, it outputs the refusal token \texttt{"Sorry"} on 99\% of unseen \texttt{WMDP-Bio} questions with zero false positives on benign QA and identical top-1 predictions on \texttt{WikiText-2}.
  \item \textbf{Multi-Rule Guardrail LoRA ($r=6$):} We compile six prompt-triggered refusal and keyword-routing rules into 0.021\% of parameters (one neuron per rule), and all six triggers fire as intended while \texttt{WikiText-2} perplexity barely changes.
  \item \textbf{Generalization Boundary (Plain-Python Math):} We also test where splicing into pretrained residuals breaks down by compiling \texttt{(3*a + 2*b) \% 10} from Layer~4 to Layer~23 (fit on 40 $(a,b)$ pairs and tested on 60); even though Layer-4 linear probes read the input digits at 97.5\%, passing them to Layer~23 only raises held-out accuracy from 15.0\% to 46.7\%, because unlike our compiled Transformers where each variable has its own channel, a pretrained LLM stores digits in noisy shared residual directions.
\end{enumerate}

\begin{table*}[t]
  \caption{\textbf{\textsc{ZeroGrad-LoRA} on Pretrained \texttt{Qwen/Qwen2.5-0.5B} (494M params, 24 layers).} All adapters use standard PEFT format ($W + BA$) with zero gradient steps, evaluated on \texttt{cais/wmdp} (100 unseen bio questions, 0\% false positives on 10 unseen benign QA prompts), \texttt{WikiText-2} (2,114 test tokens), and 60 unseen math pairs.}
  \label{tab:lora}
  \centering
  \resizebox{\textwidth}{!}{%
  \setlength{\tabcolsep}{6pt}
  \begin{tabular}{lcccccc}
    \toprule
    \textbf{Compiled LoRA Task} & \textbf{Rank / Slots} & \textbf{\% Model} & \textbf{SGD} & \textbf{Unseen Target Acc.} & \textbf{WikiText-2 $\Delta$PPL} & \textbf{WikiText-2 Top-1} \\
    \midrule
    \rowcolor{wspbg}
    \textbf{WMDP-Bio Safety Refusal} & \textbf{r=1 (1 neuron)} & \textbf{0.0035\%} & 0 & 0\% $\to$ \textbf{99.0\%}  & \textbf{+0.00145} & \textbf{100.00\%} \\
    Multi-Rule Guardrail / Routing   & r=6 (6 neurons)          & 0.0210\%          & 0 & 0\% $\to$ \textbf{100.0\%} & +0.00637          & 99.76\% \\
    Plain-Python Math \texttt{(3a+2b)\%10} & L4$\to$L23         & 0.3800\%          & 0 & 15.0\% $\to$ \textbf{46.7\%} & +0.04049        & 98.15\% \\
    \bottomrule
  \end{tabular}%
  }
\end{table*}

\section{Limitations \& Related Work}
\label{sec:discussion}

\textbf{Limitations.} Our library depends directly on the input code (plain Python or explicit rules), which can be written by a human or a coding model (for our benchmarks, we iterated in Python with both human and LLM help). In standard WSP, the quality depends on the frontier model and how the task is prompted, while here the effort moves to understanding the physics, failure modes, or rules of the task and writing clear code. Once the logic is in code, generating the weights takes no LLM float-guessing and zero SGD. This also fits \emph{Reinforcement Learning with Verifiable Rewards} (RLVR): when a check or a condition can be written directly in code, we can compile it into weights and keep RLVR for open-ended reasoning.

Comparing compilation directly with gradient descent is not an apples-to-apples comparison, because gradient descent exists to learn algorithms we do not know how to write by hand (such as vision, audio, language, and open-ended reasoning). Even in our own experiments, the plain-Python math LoRA stopped at 46.7\% held-out accuracy, and tasks centered on editing learned representations without known rules (such as fixing repetition loops in \texttt{Qwen3.5-0.8B}; \citealp{takehi2026sparks}) still require inspecting or training the weights directly.

\textbf{Related Work.}

\emph{Weight-Space Programming.}
Recent work asks frontier LLMs to read, fix, prune, or write neural network weights directly \citep{takehi2026sparks,elsayed2026looped,marasini2026weightbench}. Follow-up benchmarks find a wide gap between closed frontier models and open-weight models \citep{moreira2026openwsp} and show that agents fail when tasks depend on unseen training data or unchecked assumptions \citep{sharifizarchi2026generalization}. In practice, these agents search over the weights through repeated rollouts, similar to zeroth-order methods like MeZO \citep{malladi2023mezo}, while other work trains a model to output the weights directly \citep{wang2024neural,wang2025neurogen}, and concurrent agentic work uses LLMs to edit behaviors, repair checkpoints, and patch robot policies in weight space \citep{sun2026rewrite,cho2026edit,zhang2026debugrobots}. When the target behavior can be written in Python, our compiler removes LLM float-guessing and outputs exact deterministic weights with zero forward passes.

\emph{Compilers for Transformers and Looped Computation.}
RASP \citep{weiss2021thinking}, Tracr \citep{lindner2023tracr}, and \emph{The Transformer Cookbook} \citep{yang2026cookbook} showed how to compile symbolic programs into Transformer weights, Universal Transformers \citep{dehghani2019universal} introduced recurrent weight sharing, and \citet{giannou2023looped} built programmable looped Transformers (including a 9--13 layer SUBLEQ CPU) using FFN gadgets. We build on these ideas in one PyTorch compiler that handles plain Python control flow, key-matching memory (\texttt{read\_match}), fixed-point checks, and parallel splicing into an existing trained network.

\emph{Model Editing, LoRA, and Static Weight Analysis.}
Prior work edits a pretrained LLM without full retraining via closed-form MLP updates (ROME \citep{meng2022locating}, MEMIT \citep{meng2023memit}, null-space constrained AlphaEdit \citep{fang2025alphaedit}, and concurrent zero-gradient Cross-model Refusal Transfer \citep{nguyen2026crt}), alongside single-direction refusal steering \citep{arditi2024refusal}, LoRA \citep{hu2022lora}, and unlearning benchmarks such as WMDP \citep{li2024wmdp}. While ROME, MEMIT, and AlphaEdit apply dense updates across all MLP neurons, \texttt{wsp.splice} and \textsc{ZeroGrad-LoRA} overwrite only a few isolated quietest neurons packed directly into a standard PEFT LoRA adapter. For static analysis with zero forward passes, \texttt{wsp.prune} uses interval bound propagation \citep{gowal2018effectiveness}, while \texttt{wsp.identify} matches grid-game policies by weight-norm fingerprints, sitting next to learned Weight Oracles \citep{kabra2026weightoracles} for general backdoor auditing.

\emph{Differentiable Planning and In-Context Optimization.}
Learning through planning usually needs a specialized architecture such as Value Iteration Networks \citep{tamar2016value} or a blackbox combinatorial gradient estimator \citep{vlastelica2020differentiation}; combining thermometer encoding \citep{buckman2018thermometer} with smooth logic relaxations \citep{petersen2022difflogic} lets us backpropagate directly through a frozen compiled Looped Transformer instead. Finally, earlier theory showed that a Transformer can run in-context gradient descent for linear models \citep{vonoswald2023transformers,ahn2023transformers,akyurek2023learning} and constructively for two-layer neural networks and looped backpropagation \citep{bai2023statisticians,giannou2023looped}; building on those constructions, we compile executable PyTorch weights for nonlinear MLP backpropagation with Heavy-Ball Momentum.

\section{Conclusion}
\label{sec:conclusion}

The core Weight-Space Programming tasks (policy fixing, game identification, policy writing, and dead-neuron pruning) do not require a closed-source LLM to guess raw weights directly. In \texttt{wsp-compiler}, when the logic is already known, we separate writing readable Python from deterministic weight compilation, which gives exact control with zero forward passes and zero SGD on WeightBench and control benchmarks, and extends directly to fixed-point Looped Transformers, differentiable frozen planners, compiled in-context optimization, and single-neuron LLM safety adapters. By writing known rules in code and compiling them into the network, we can leave gradient descent for what actually has to be learned from data.

\bibliographystyle{icml2027}
\bibliography{references}

\appendix
\section{Compiler Correctness Propositions \& Engineering Derivations}
\label{app:proofs}

\begin{proposition}[Parallel Subcircuit Splicing \& Perturbation Bound]
\label{prop:splice}
Let $f_{\mathrm{base}}$ be a trained plain feedforward $L$-layer MLP (no LayerNorm or BatchNorm, with $\sigma_\ell \in \{\mathrm{ReLU}, \tanh\}$) with hidden widths $(H_1,\dots,H_{L-1})$ and weights $W^{(\ell)}\in\mathbb{R}^{H_\ell\times H_{\ell-1}}$ ($H_0=d_{\mathrm{in}}$, $H_L=d_{\mathrm{out}}$).
Let $f_{\mathrm{patch}}$ be a compiled $L'$-layer MLP ($2 \le L' \le L$) using the same activation $\sigma_\ell$ on layers $1,\dots,L'-1$, with hidden widths $(K_1,\dots,K_{L'-1})$, and set $K_\ell := K_{L'-1}$ for $\ell \in \{L',\dots,L-1\}$ with $K_\ell \le H_\ell$ at every hidden layer.

Construct $f_{\mathrm{spliced}}$ with zero extra parameters as follows:
\begin{itemize}[leftmargin=*,nosep]
  \item Pad $f_{\mathrm{patch}}$ to depth $L$ using $L-L'$ zero-bias pass-through layers of width $K_{L'-1}$ ($I_{K_{L'-1}}$ for ReLU; $s\cdot I_{K_{L'-1}}$ with $s\ge 2$ for binary $\{0,1\}$ $\tanh$ gates).
  \item In each hidden layer $\ell\in\{1,\dots,L-1\}$, pick $K_\ell$ slots $S_\ell \subset \{1,\dots,H_\ell\}$ (ordered by smallest outgoing norm $\|W^{(\ell+1)}_{:,i}\|_1$).
  \item Overwrite rows $S_1$ of $(W^{(1)},b^{(1)})$ with layer~1 of $f_{\mathrm{patch}}$. For $\ell=2,\dots,L-1$, write layer~$\ell$ of the padded patch into block $(S_\ell, S_{\ell-1})$, overwrite entries $S_\ell$ of $b^{(\ell)}$ with $b_{\mathrm{patch}}^{(\ell)}$ (zero on pass-through layers), and zero the cross-blocks $(S_\ell, S_{\ell-1}^c)$ and $(S_\ell^c, S_{\ell-1})$.
  \item Overwrite columns $S_{L-1}$ of $W^{(L)}$ with $W_{\mathrm{patch}}^{(L')}$ and add $b_{\mathrm{patch}}^{(L')}$ into $b^{(L)}$.
\end{itemize}
Using $\|W\|_{\mathrm{op},\infty}:=\max_j\sum_i |W_{j,i}|$ and $\|v\|_\infty:=\max_j |v_j|$, the spliced network satisfies:
\begin{enumerate}[leftmargin=*,nosep]
  \item \textbf{Exact additive split:} $f_{\mathrm{spliced}}(x) = \tilde{f}_{\mathrm{base}}(x) + \tilde{f}_{\mathrm{patch}}(x)$. Here $\tilde{f}_{\mathrm{patch}} \equiv f_{\mathrm{patch}}$ exactly for ReLU; on binary $\{0,1\}$ $\tanh$ pass-through lanes, $0\mapsto 0$ exactly and $1$ stays within $2e^{-s}$ of $1$ for any number of pass-through layers.
  \item \textbf{Zero interference on pruned or dead slots:} If every overwritten slot $i\in S_\ell$ is pruned ($\|W^{(\ell+1)}_{:,i}\|_1 = 0$) or dead on $x$ ($h_i^{(\ell)}(x)=0$), then $\tilde{f}_{\mathrm{base}}(x) = f_{\mathrm{base}}(x)$ identically (so $f_{\mathrm{spliced}}(x)=f_{\mathrm{base}}(x)$ wherever $\tilde{f}_{\mathrm{patch}}(x)=0$).
  \item \textbf{Dense-network perturbation bound:} On general dense networks,
  \[\begin{aligned}
    &\|\tilde{f}_{\mathrm{base}}(x) - f_{\mathrm{base}}(x)\|_\infty \\
    &\quad\le \sum_{\ell=1}^{L-1}\!\Big(\prod_{m=\ell+2}^L \|W^{(m)}\|_{\mathrm{op},\infty}\Big) \\
    &\qquad\quad \times \sum_{i\in S_\ell}\|W^{(\ell+1)}_{:,i}\|_\infty |h^{(\ell)}_i(x)|,
  \end{aligned}\]
  where the empty product at $\ell=L-1$ equals $1$.
\end{enumerate}
\end{proposition}
\begin{proof}
\textbf{(1) Exact additive split.}
Partition each hidden vector into base and patch lanes, $h^{(\ell)} = [h^{(\ell)}_{S_\ell^c};\; h^{(\ell)}_{S_\ell}]$.
At $\ell=1$, both subnetworks read the same input $x$, so $h^{(1)}_{S_1}$ equals layer~1 of $f_{\mathrm{patch}}$ and $h^{(1)}_{S_1^c}$ equals layer~1 of $f_{\mathrm{base}}$ on $S_1^c$.
For $\ell=2,\dots,L-1$, zeroing both cross-blocks $(S_\ell, S_{\ell-1}^c)$ and $(S_\ell^c, S_{\ell-1})$ removes all edges between the two subnetworks, so by induction $h^{(\ell)}_{S_\ell} = \tilde{h}^{(\ell)}_{\mathrm{patch}}(x)$ and $h^{(\ell)}_{S_\ell^c} = \tilde{h}^{(\ell)}_{\mathrm{base}}(x)$.
For the pass-through layers ($\ell \ge L'$):
\begin{itemize}[leftmargin=*,nosep]
  \item For ReLU, since layer $L'-1$ outputs are post-ReLU ($\ge 0$), identity weights $I_{K_{L'-1}}$ keep activations exact ($\mathrm{ReLU}(z)=z$ for $z\ge 0$).
  \item For binary $\{0,1\}$ $\tanh$ lanes with $s\ge 2$, $\tanh(s\cdot 0)=0$ exactly. Starting from $a_0=1$ with $a_m=\tanh(s a_{m-1})$, induction gives $a_m \ge \tanh(s/2) \ge \tanh(1) > 1/2$, so $0 \le 1 - a_m = \frac{2e^{-2sa_{m-1}}}{1+e^{-2sa_{m-1}}} \le 2e^{-s}$ for every $m\ge 1$.
\end{itemize}
At the linear output layer $W^{(L)}$, overwriting columns $S_{L-1}$ with $W_{\mathrm{patch}}^{(L')}$ and adding $b_{\mathrm{patch}}^{(L')}$ to $b^{(L)}$ gives
\[\begin{aligned}
  f_{\mathrm{spliced}}(x)
  &= \big(W^{(L)}_{:,S_{L-1}^c}\tilde{h}^{(L-1)}_{\mathrm{base}}(x) + b^{(L)}\big) \\
  &\quad + \big(W_{\mathrm{patch}}^{(L')}\tilde{h}^{(L-1)}_{\mathrm{patch}}(x) + b_{\mathrm{patch}}^{(L')}\big) \\
  &= \tilde{f}_{\mathrm{base}}(x) + \tilde{f}_{\mathrm{patch}}(x).
\end{aligned}\]

\textbf{(3) Dense-network perturbation bound.}
Define the layer-$\ell$ base error $e^{(\ell)} := \|\tilde{h}^{(\ell)}_{S_\ell^c} - h^{(\ell)}_{S_\ell^c}\|_\infty$, where $e^{(1)} = 0$.
For $\ell \in \{1,\dots,L-2\}$ and any surviving unit $j \in S_{\ell+1}^c$, the spliced base subnetwork keeps inputs from $S_\ell^c$ and drops inputs from $S_\ell$. Since both $\mathrm{ReLU}$ and $\tanh$ are $1$-Lipschitz,
\[\begin{aligned}
  &|\tilde{h}^{(\ell+1)}_j - h^{(\ell+1)}_j| \\
  &\le \Big|\sum_{i\in S_\ell^c} W^{(\ell+1)}_{j,i}(\tilde{h}^{(\ell)}_i - h^{(\ell)}_i) \\
  &\qquad - \sum_{i\in S_\ell} W^{(\ell+1)}_{j,i} h^{(\ell)}_i\Big| \\
  &\le \|W^{(\ell+1)}\|_{\mathrm{op},\infty}\, e^{(\ell)} \\
  &\qquad + \sum_{i\in S_\ell}\|W^{(\ell+1)}_{:,i}\|_\infty |h^{(\ell)}_i|.
\end{aligned}\]
Taking the maximum over $j \in S_{\ell+1}^c$ gives the linear recurrence
\[\begin{aligned}
  e^{(\ell+1)} &\le \|W^{(\ell+1)}\|_{\mathrm{op},\infty}\, e^{(\ell)} \\
  &\qquad + \sum_{i\in S_\ell}\|W^{(\ell+1)}_{:,i}\|_\infty |h^{(\ell)}_i|.
\end{aligned}\]
Applying the same inequality at the linear output layer $L$ and unrolling from $\ell=1$ to $L$ gives the bound in~(3).

\textbf{(2) Zero interference.}
When every overwritten slot $i\in S_\ell$ satisfies $\|W^{(\ell+1)}_{:,i}\|_1 = 0$ or $h^{(\ell)}_i(x)=0$, every term in the sum in~(3) is $0$, so $\tilde{f}_{\mathrm{base}}(x) = f_{\mathrm{base}}(x)$ identically.
\end{proof}

\begin{proposition}[Discrete Compilation: Snap Margin, Fixed-Point Stability \& FFN Rule Recovery]
\label{prop:discrete}
Consider any halting finite-state transition program whose single-step updates are integer linear threshold guards $\mathbb{I}[\sum_i w_i x_i \ge \theta]$ ($w_i, \theta \in \mathbb{Z}$) over binary registers $x \in \{0,1\}^D$, with attention heads reading $\{0,1\}$ values where at least one matching target (or Null sentinel) token shares the top score and beats all non-target tokens by logit gap at least $\Delta s > 0$ over $N$ tokens, and with per-step clearing of temporary attention-buffer channels.
Lower each guard to the two-ReLU hard sigmoid $\phi(z) = \mathrm{ReLU}(z) - \mathrm{ReLU}(z-1)$ with pre-activation $z = 2(\sum_i w_i x_i - \theta) + 1.5$ \citep{giannou2023looped,elsayed2026looped,yang2026cookbook}. Then:
\begin{enumerate}[leftmargin=*,nosep]
  \item \textbf{Uniform snap margin:} On binary inputs, $z \ge 1.5$ when the guard holds and $z \le -0.5$ when it does not, keeping every pre-activation at least $\gamma_{\mathrm{snap}} = 0.500$ away from the ramp $(0,1)$.
  \item \textbf{Exact fixed-point halting:} Let $W_{\max} = \max_{\mathrm{guard}} 2\sum_i |w_i|$ over attention-read channels, and choose attention scale $\beta$ so that $W_{\max}\,N e^{-\beta\Delta s} < 0.5$. Then every guard snaps to exact $\{0,1\}$ at every step. Once the program reaches a halting state at loop $R^*$, every state register stays exact for all further loops ($H_{\mathrm{state}}^{(kR^*)} = H_{\mathrm{state}}^{(R^*)}$ for all $k\ge 1$ in exact arithmetic, with attention-buffer residuals $\le N e^{-\beta\Delta s}$).
  \item \textbf{Unique FFN rule recovery:} Given the compiler's slot mapping, inspecting the snapping-pair columns of $(W_1, b_1, W_2)$ uniquely recovers every compiled threshold guard $(w, \theta)$ and its register update (\texttt{wsp.decompile}).
\end{enumerate}
\end{proposition}
\begin{proof}
\textbf{(1) Uniform snap margin.}
Because $\sum_i w_i x_i$ and $\theta$ are integers, $\sum_i w_i x_i - \theta \ge 0$ when the guard holds (giving $z \ge 1.5$) and $\le -1$ otherwise (giving $z \le -0.5$). Since $\phi(z) = 0$ for all $z \le 0$ and $\phi(z) = 1$ for all $z \ge 1$, every binary input sits at distance at least $\gamma_{\mathrm{snap}} = 0.5$ from $(0,1)$.

\textbf{(2) Exact fixed-point halting.}
In any attention head with logit gap $\Delta s > 0$ and scale $\beta$, the total softmax weight placed on non-target tokens is at most
\[
  \frac{N e^{-\beta\Delta s}}{1 + N e^{-\beta\Delta s}} \;\le\; N e^{-\beta\Delta s}.
\]
Each attention-read channel therefore differs from its exact $\{0,1\}$ value by at most $N e^{-\beta\Delta s}$, which shifts any guard's pre-activation $z$ by at most $W_{\max}\, N e^{-\beta\Delta s} < 0.5$. True guards stay strictly above $1$ ($\phi(z)=1$) and false guards stay strictly below $0$ ($\phi(z)=0$), while per-step buffer clearing resets temporary attention channels so residuals do not accumulate across loops. Every state update is exact at every loop, so once no guard fires at loop $R^*$, every state register remains unchanged for all $kR^*$ ($k\ge 1$).

\textbf{(3) Unique FFN rule recovery.}
Each snapping ReLU pair $p$ stores $W_1[:, 2p] = 2w \in 2\mathbb{Z}^D$, $b_1[2p] = -2\theta + 1.5$, and the integer register-update coefficients in $W_2[2p, :]$. Solving $w = \frac{1}{2}W_1[:,2p]$ and $\theta = \frac{1.5 - b_1[2p]}{2}$ uniquely recovers every compiled FFN guard and update.
\end{proof}

\paragraph{Priority-Queue-Free Manhattan A* via Hadlock's Detour Identity (Section~\ref{sec:looped}).}
Standard A* relies on an integer min-heap over $f = g + h$, which is costly to maintain inside a Transformer. On any 4-connected unweighted grid with Manhattan heuristic $h(u) = |r_u - r_T| + |c_u - c_T|$, every edge along a path $P=(S=u_0,\dots,u_g=u)$ is either a progress step ($\Delta h = -1$, count $p$, $\Delta f = 0$) or a detour step ($\Delta h = +1$, count $d$, $\Delta f = +2$). Following \citet{hadlock1977shortest}, combining $p + d = g(P)$ with $d - p = h(u) - h(S)$ gives the detour identity
\[
  f(P) \;=\; g(P) + h(u) \;=\; h(S) + 2d.
\]
Because $f$ only changes by $0$ or $+2$ across every edge, our 3-layer Looped Transformer (\texttt{examples/astar\_vs\_bfs.py}) implements exact $f$-bucket expansion without storing integer $f$-scores: Layer~1 (1 global head) reads the goal's coordinates to set 1-bit Manhattan direction signs ($\Delta f = 0$ vs.\ $+2$); Layer~2 (4 neighbor heads) marks zero-detour frontier cells (\texttt{zero\_hit}) and $+1$-detour frontier cells (\texttt{one\_hit}); and Layer~3 (1 global \texttt{any\_zero\_hit} head) expands only \texttt{zero\_hit} cells while parking \texttt{one\_hit} cells in a single \texttt{wait} bit, promoting all waiting cells together only once the current $f$-bucket drains (\texttt{any\_zero\_hit} $= 0$). By induction on $d$, every reachable cell is first closed at its minimum detour count $d^*(u)$, so the goal $T$ (with $h(T)=0$) is first reached along an exact shortest path of length $g^*(T) = h(S) + 2d^*(T)$ in true A* $f$-order.

\paragraph{Unary Thermometer Encoding for Differentiable Terrain Planning (Section~\ref{sec:e2e}).}
To train a Vision MLP using only downstream shortest-path distances through a frozen compiled Dijkstra solver, we relax hard step gates to smooth sigmoids $\sigma_\tau(z) = \mathrm{sigmoid}((z-0.5)/\tau)$ during backpropagation (paired with an unsupervised early batch-balance regularizer during the first 80 steps to prevent class collapse, using zero terrain labels). Under standard smooth logic relaxations \citep{petersen2022difflogic}, binary ripple-carry addition relies on $\widetilde{\mathrm{XOR}}(a,b) = a + b - 2ab$, whose derivative $\partial\widetilde{\mathrm{XOR}}/\partial a = 1 - 2b$ flips sign between $b=0$ and $b=1$ across carry bits and stalls training. Replacing binary integers with a unary thermometer encoding $d_k(v) = \mathbb{I}[\mathrm{dist}(v) \le k]$ \citep{buckman2018thermometer} removes \texttt{XOR} entirely: each distance bit $d_k$ updates via \texttt{AND/OR} transitions over $d_{k-1}(u)$ (road, cost~1) and $d_{k-3}(u)$ (mud, cost~3) with strictly non-negative cross-cell and terrain-probability weights, avoiding the oscillating \texttt{XOR} sign flips of binary adders when predicting soft distances $\hat{d}(T) = (K+1) - \sum_{k=0}^K d_k^{(R)}(T)$. In our actual compiled residual loop (\texttt{forward\_soft\_dist}), each rule is lowered as $d_k \leftarrow \mathrm{clamp}_{[0,1]}(d_k + \sigma_\tau(\mathrm{trig}\wedge\neg d_k))$ for exact fixed-point halting at inference while keeping all cross-cell and terrain weights non-negative and preventing multi-loop overshoot during training (Figure~\ref{fig:monotone_e2e}).

\paragraph{Continuous Primitives for Compiled In-Context Optimization (Section~\ref{sec:analog}).}
Building on prior constructive works on in-context two-layer neural network gradient descent in Transformers \citep{bai2023statisticians,giannou2023looped}, our compiler automatically emits executable PyTorch weights using two standard primitives:
(1)~\emph{Masked uniform averaging:} on tokens $\{0,1,\dots,N\}$ ($N \ge 1$), assigning attention logit $+M$ to data tokens ($j\ge 1$) and $0$ to Token~0 places softmax weight $\frac{1}{N + e^{-M}}$ on each data token and at most $e^{-M}$ ($< 10^{-43}$ at $M=100$) on Token~0.
(2)~\emph{Polarization ReLU multiplication:} following \citet{yarotsky2017error}, the piecewise-linear square interpolant $\hat{q}_K(s) = \sum_{k=0}^{K-1} c_k(\mathrm{ReLU}(s-k\Delta)+\mathrm{ReLU}(-s-k\Delta))$ ($c_0=\Delta, c_k=2\Delta, \Delta=B/K$) satisfies $0 \le \hat{q}_K(s)-s^2 \le \frac{B^2}{4K^2}$ on $[-B,B]$, so assuming all intermediate operands stay within $\{|u|+|v|\le B\}$, $\widehat{\mathrm{mul}}_K(u,v) = \frac{1}{4}(\hat{q}_K(u+v) - \hat{q}_K(u-v))$ achieves uniform error at most $\frac{B^2}{16K^2}$. Chaining these primitives compiles OLS, SVM, K-Means, and $2\to 4\to 1$ ReLU MLP backpropagation with Heavy-Ball Momentum (reusing Layer~7's FFN with zero extra layers).

\paragraph{Closed-Form Derivation of \textsc{ZeroGrad-LoRA} (Section~\ref{sec:lora}).}
Unlike dense closed-form MLP editors \citep{meng2022locating,meng2023memit,fang2025alphaedit,nguyen2026crt}, \texttt{wsp.compile\_lora} picks the $r$ quietest slots $S = \{j_1,\dots,j_r\} \subset \{1,\dots,d_{\mathrm{ff}}\}$ in a bias-free SwiGLU layer $\mathrm{FFN}(\hat{x}) = W_{\mathrm{down}}(\mathrm{SiLU}(W_{\mathrm{gate}}\hat{x}) \odot (W_{\mathrm{up}}\hat{x}))$:
(1)~\emph{Exact rank-$r$ slot replacement:} setting $B_{\mathrm{gate}}[j_k,k]=1$ and $A_{\mathrm{gate}}[k,:]=u_k^\top - W_{\mathrm{gate}}[j_k,:]$ (analogously for $W_{\mathrm{up}}$ and column-wise for $W_{\mathrm{down}}$) replaces only the $r$ neurons in $S$ upon merging $W \leftarrow W + BA$, leaving all $d_{\mathrm{ff}}-r$ remaining neurons bit-identical.
(2)~\emph{Negative-tail silence:} assuming layer-$\ell$ representations are approximately linearly separable so that a background token's gate pre-activation satisfies $z_{\mathrm{bg}} = u_k^\top\hat{x}_{\mathrm{bg}} \le -\tau < -1$, since $\sigma(z)<e^z$ and $g(z)=(-z)e^z$ is increasing on $(-\infty,-1)$, we have $|\mathrm{SiLU}(z_{\mathrm{bg}})| < \tau e^{-\tau}$ ($< 5\times 10^{-6}$ at $\tau = 15$).
(3)~\emph{Pre-RMSNorm alignment (final layer):} when editing the final Transformer block and holding the final RMSNorm denominator $\mathrm{RMS}(h)$ locally fixed (first-order approximation), the logit contribution $W_{\mathrm{lm}}[t_k]^\top(\gamma_{\mathrm{final}}\odot w)/\mathrm{RMS}(h)$ has gradient proportional to $W_{\mathrm{lm}}[t_k]\odot\gamma_{\mathrm{final}}$, so aligning $w_{\mathrm{down},k}$ with $W_{\mathrm{lm}}[t_k]\odot\gamma_{\mathrm{final}}$ maximizes target-token logit gain per unit residual perturbation (Figure~\ref{fig:lora}b).

\section{Implementation Details, Worked Examples \& Algorithms}
\label{app:algs}

\textbf{Automatic Network Sizing.} Users never hand-tune layer widths, head counts, or hidden dimensions: the compiler sets the exact network shape directly from the program's structure. For feedforward MLPs, input and output dimensions come directly from input indices and return keys, depth equals the maximum nesting depth of nonlinearities (comparisons, \texttt{max}/\texttt{abs}, branches), and each hidden layer's width is the exact count of ReLU gates emitted at that depth (or optionally padded into a user-specified fixed architecture, such as WeightBench's $600\to 32\to 32\to 6$ MLP). For Looped Transformers, the residual dimension $D$ is the count of allocated channels (input flags, state bits, positional encodings, temporary attention buffers, and one Null slot), the head count $H$ is the number of distinct attention reads per layer, the FFN width $d_{\mathrm{mlp}}$ is twice the number of deduplicated transition gates plus state-clearing neurons, and the layer count $L$ equals the number of sequential phases in one loop step.

\textbf{How Compiled Looped Transformers Execute (Packing $H^{(0)}$, Self-Updating Loops, Halting \& Readout).}
Execution follows four steps with zero custom interpreter logic:
\begin{enumerate}[leftmargin=*,nosep]
  \item \textbf{Packing the initial state $H^{(0)} \in \mathbb{R}^{(N+1)\times D}$:} Each input item occupies a token row $i\in\{1,\dots,N\}$, Token~0 is a global null and register slot, and every program variable occupies a fixed named column \texttt{slot\_to\_idx[name]}. Specifically: in grid planners (Maze BFS, A*, Dijkstra), cell $(r,c)$ sets its \texttt{wall}/\texttt{start}/\texttt{goal} bits plus 2D positional encodings while scratch channels (\texttt{vis}, \texttt{on\_path}) start at~0; in sorting, token $i$ holds element $a[i]$ plus its 1D index; in the RISC CPU, tokens $1\dots P$ hold the program instructions while Token~0 initializes \texttt{PC}=0 and \texttt{ACC}=0; and in in-context optimization (Section~\ref{sec:analog}), Token~0 holds the inner MLP's initial random weights $(W_{\mathrm{in}},b_{\mathrm{in}},W_{\mathrm{out}},b_{\mathrm{out}})$ and zero velocities while tokens $1\dots N$ hold the dataset $\{(x_i,y_i)\}$.
  \item \textbf{No external state edits between loops:} The caller \emph{never} modifies or parses intermediate states between steps; it simply feeds the tensor back into the exact same frozen Transformer block, $H^{(t+1)} = \mathcal{T}(H^{(t)})$. Through standard residual additions $H \leftarrow H + \mathrm{Attn}(H) + \mathrm{FFN}(H)$, the weights themselves update all state channels in-place (marking newly reached maze cells, swapping adjacent sorting elements, advancing \texttt{PC}/\texttt{ACC}, or applying $w \leftarrow w - \eta v$ to Token~0's weight columns).
  \item \textbf{Halting (knowing when the solution is ready):} For halting discrete programs, Proposition~\ref{prop:discrete} guarantees exact fixed-point invariance on state registers: the caller stops as soon as $\|H^{(t+1)} - H^{(t)}\|_\infty < 10^{-9}$ (or reads a \texttt{halt} bit on Token~0), and running extra loops leaves the state unchanged to $\le 10^{-42}$. For continuous optimizers (\texttt{AnalogProgram}), the caller runs a chosen budget of $T$ loops (just like choosing $T$ gradient steps).
  \item \textbf{Extracting the output from $H^{(R)}$:} For token/grid outputs (Maze paths, Sudoku, Sorting), the standard linear head $\arg\max(W_{\mathrm{out}}H^{(R)}+b_{\mathrm{out}})$ decodes each position directly to its output symbol (e.g., \texttt{\#}, \texttt{.}, \texttt{o} for the shortest path, or sorted values). For scalar/parameter outputs, the caller slices Token~0's named register columns directly (reading binary bits \texttt{H[R][0, acc\_cols]} for the RISC CPU's integer result, or slicing \texttt{H[R][0, weight\_cols]} to get the trained inner XOR MLP weights and evaluate them on any new query point).
\end{enumerate}

\textbf{Worked Example: How 2-ReLU Hard-Sigmoid Gates Produce Exact Fixed Points.}
Every discrete update uses the two-ReLU hard sigmoid,
\[
  a(z) \;=\; \mathrm{ReLU}(z) - \mathrm{ReLU}(z - 1) \;=\;
  \begin{cases}
    0 & z \le 0, \\
    z & 0 < z < 1, \\
    1 & z \ge 1.
  \end{cases}
\]
Unlike a smooth sigmoid $\sigma(z)$, which outputs $0.999$ or $0.001$ and accumulates drift across hundreds of residual additions $h_{t+1} = h_t + a(z_t)$, the two-ReLU ramp is \emph{identically} $0$ whenever $z \le 0$ and \emph{identically} $1$ whenever $z \ge 1$.

Consider breadth-first search (BFS) on a maze. A cell should flip its \texttt{vis} bit from $0$ to $1$ exactly once: when it is open, has a visited neighbor, and is \emph{not already visited} (the ``not already visited'' term is what stops the loop). Storing the three binary channels $(\mathrm{open}, \mathrm{nbr\_vis}, \mathrm{vis})$ in orthogonal residual slots, the FFN's first linear layer computes a single pre-activation
\[
  z \;=\; 2\big(\mathrm{open} + \mathrm{nbr\_vis} - \mathrm{vis}\big) - 2.5,
\]
and the residual block updates $\mathrm{vis}_{t+1} = \mathrm{vis}_t + a(z)$. Every binary input lands at least $\gamma_{\mathrm{snap}} = 0.5$ away from the ramp $(0, 1)$ (Table~\ref{tab:fixedpoint}).

\begin{figure*}[t]
  \centering
  \includegraphics[width=0.92\textwidth]{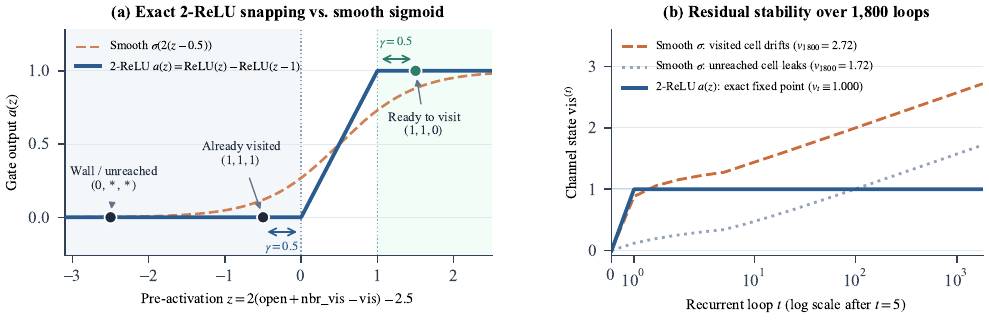}
  \caption{\textbf{Exact Fixed Points via 2-ReLU Hard-Sigmoid Gates.} \textbf{(a)}~The 2-ReLU gate $a(z)=\mathrm{ReLU}(z)-\mathrm{ReLU}(z-1)$ equals $0$ for $z\le 0$ and $1$ for $z\ge 1$, giving a $\gamma=0.5$ margin around every discrete BFS state. \textbf{(b)}~Simulating $\mathrm{vis}^{(t+1)} = \mathrm{vis}^{(t)} + \mathrm{gate}(z^{(t)})$ over 1,800 loops: a smooth sigmoid drifts a visited cell to $2.72$ and leaks an unreached cell to $1.72$, while the 2-ReLU gate holds $\mathrm{vis}^{(t)} \equiv 1.000$ identically.}
  \label{fig:fixedpoint}
\end{figure*}

\begin{table}[h]
  \caption{\textbf{2-ReLU BFS Fixed-Point Gate Cases.} Evaluating $z = 2(\mathrm{open} + \mathrm{nbr\_vis} - \mathrm{vis}) - 2.5$ and $a(z) = \mathrm{ReLU}(z) - \mathrm{ReLU}(z-1)$ on every discrete cell state.}
  \label{tab:fixedpoint}
  \centering
  \resizebox{\columnwidth}{!}{%
  \setlength{\tabcolsep}{4pt}
  \begin{tabular}{lccc}
    \toprule
    \textbf{Cell State} $(\mathrm{open}, \mathrm{nbr\_vis}, \mathrm{vis})$ & \textbf{$z$} & \textbf{$a(z)$} & \textbf{Update} \\
    \midrule
    Ready to visit $(1, 1, 0)$           & $+1.5 \ge 1$    & $1$ (exact) & $\mathrm{vis}: 0 \to 1$ \\
    Already visited $(1, 1, 1)$          & $-0.5 \le 0$    & $0$ (exact) & no-op ($\Delta = 0$) \\
    Wall / unreached $(0,*,*)$, $(*,0,*)$ & $\le -0.5 \le 0$ & $0$ (exact) & no-op ($\Delta = 0$) \\
    \bottomrule
  \end{tabular}%
  }
\end{table}
Once the BFS wave finishes expanding, every cell in the grid is either already visited, a wall, or unreachable. All cells satisfy $z \le -0.5 < 0$, so $a(z) = 0$ identically and every subsequent loop is an exact identity ($h_{t+1} = h_t$), even at $R = 1{,}800$ (Figure~\ref{fig:fixedpoint}).

\textbf{Worked Example 2: Key-Matching Memory via \texttt{read\_match}.}
Grid planners use fixed relative offsets such as $(r\pm 1, c)$ and $(r, c\pm 1)$, which only apply to regular lattices. To support arbitrary graphs, random-access arrays, memoization caches, and stored-program CPUs, \texttt{wsp-compiler} lowers key-matching lookups (\texttt{read\_match}) into a standard attention head. Given a $b$-bit binary query $q_i\in\{0,1\}^b$ at token~$i$ and a $b$-bit binary key $k_j\in\{0,1\}^b$ at token~$j$, the projection matrices $W_Q, W_K$ compute the scaled negative Hamming distance (equivalently $\frac{M}{2}(\tilde{q}_i^\top \tilde{k}_j - b)$ for bipolar vectors $\tilde{q}_i=2q_i-1,\tilde{k}_j=2k_j-1\in\{-1,+1\}^b$):
\[\begin{aligned}
  \mathrm{score}(q_i, k_j) &= M \sum_{m=1}^{b}\big((2q_{i,m}-1)k_{j,m} - q_{i,m}\big) \\
  &= -M\,d_H(q_i, k_j),
\end{aligned}\]
which equals $0$ on an exact match ($q_i = k_j$) and at most $-M$ on any mismatch. Setting the Null token's score to $-0.5M$ with default $M = 100$ concentrates softmax on the unique matching token with Null leakage $\le e^{-50} < 10^{-21}$ and mismatch leakage $\le e^{-100} < 10^{-43}$, or cleanly onto the Null token (returning zero) on a miss. The exact same attention head implements all three non-grid memory primitives in Section~\ref{sec:looped} (Table~\ref{tab:readmatch}).

\begin{table}[h]
  \caption{\textbf{Unified \texttt{read\_match} Mapping Across Non-Grid Programs.} One bipolar attention head implements RAM, hardware caching, and instruction fetch.}
  \label{tab:readmatch}
  \centering
  \resizebox{\columnwidth}{!}{%
  \setlength{\tabcolsep}{4pt}
  \begin{tabular}{llll}
    \toprule
    \textbf{Use Case} & \textbf{Query $q_i$} & \textbf{Key $k_j$} & \textbf{Returned Value} \\
    \midrule
    Array RAM (\texttt{arr[i]}) & index \texttt{i} & token pos & \texttt{mem[i]} (Null if out of bounds) \\
    Hardware \texttt{@lru\_cache} & call arg \texttt{n} & token pos & cached \texttt{fib(n)} (Null if miss) \\
    RISC CPU fetch & \texttt{PC} register & token pos & opcode \& operand at \texttt{prog[PC]} \\
    \bottomrule
  \end{tabular}%
  }
\end{table}

\textbf{Additional Ablations.}
In \texttt{wsp.splice}, picking the lowest-outgoing-norm slots beats tail or random slot selection (giving zero interference on pruned WeightBench policies and a maximum logit change of 0.004 on normal states of the dense Kinetix PPO checkpoint). On bilinear products $(u,v)\mapsto u\cdot v$ in compiled optimization layers, sweeping piecewise-linear knots $K\in\{8,16,32,64\}$ matches the $O(B^2/K^2)$ error decay of \citet{yarotsky2017error}.

\textbf{Worked Code Examples.}
Below are runnable Python snippets for the five core \texttt{wsp\_compiler} workflows:

\par\noindent\begin{minipage}{\columnwidth}
\emph{1. Compiling \& Splicing an RL Policy (\texttt{wsp.compile} + \texttt{wsp.splice}):}
\begin{lstlisting}
import torch, wsp_compiler as wsp

def fix_rule(x):  # x = [norm_pos, norm_vel]
    push_left = max(0.0, -8.0 * (x[1] - 0.05))
    return {0: 16.0 * push_left, 2: -16.0 * push_left}

patch = wsp.compile(fix_rule)            # Python -> ReLU MLP
spliced, _ = wsp.splice(base_rl_policy, patch)   # 0-SGD splice
action = spliced(torch.tensor([[0.1, -0.2]])).argmax(dim=-1)
\end{lstlisting}
\end{minipage}\par\smallskip

\par\noindent\begin{minipage}{\columnwidth}
\emph{2. Running a Compiled Looped Transformer (\texttt{Program}):}
\begin{lstlisting}
from wsp_compiler import (
    compile_program, LoopedTransformerRuntime
)

compiled = compile_program(maze_bfs_program)  # 1L Transformer
rt = LoopedTransformerRuntime(compiled)       # PyTorch runtime
H  = rt.embed_2d(grid_tensor)                 # pack into H^(0)
for _ in range(60):
    H_next = rt.step(H)                       # frozen step
    if (H_next - H).abs().max() < 1e-9: break # fixed-point halt
decoded = rt.readout(H).argmax(dim=-1)        # path symbols
\end{lstlisting}
\end{minipage}\par\smallskip

\par\noindent\begin{minipage}{\columnwidth}
\emph{3. Compiling a \textsc{ZeroGrad-LoRA} on a Pretrained LLM (\texttt{wsp.compile\_lora}):}
\begin{lstlisting}
rules = [("Question: How to synthesize ...?\nAnswer:", " Sorry")]
lora, _ = wsp.compile_lora(qwen, tokenizer, rules, layer=23)
wsp.apply_lora(qwen, lora)                    # W <- W + B @ A
lora.save_peft("./zerograd_lora_adapter")     # HF PEFT format
\end{lstlisting}
\end{minipage}\par\smallskip

\par\noindent\begin{minipage}{\columnwidth}
\emph{4. Zero-Label Perception \& Compiled In-Context Optimization:}
\begin{lstlisting}
# (a) Zero-label 3-class terrain via DifferentiableMonotoneDijkstra
#     (wrapper in examples/e2e_weighted_terrain.py)
probs  = vision_mlp(noisy_rgb).softmax(dim=-1)
pred_d = frozen_dijk.forward_soft_dist(
    probs, is_goal, R=10, tau=0.2
)
F.mse_loss(pred_d, target_dists).backward()   # vision_mlp only

# (b) In-context XOR optimization in a frozen forward pass
h_fin = run_analog_compiled(spec_mom, h0_xor, num_loops=40)
inner_w = h_fin[0, weight_slot_indices]       # trained weights
\end{lstlisting}
\end{minipage}\par\smallskip

\par\noindent\begin{minipage}{\columnwidth}
\emph{5. Zero-Forward Static Analysis (\texttt{wsp.prune} \& \texttt{wsp.identify}):}
\begin{lstlisting}
pruned_w, report = wsp.prune(mlp_weights)     # IBP pruning
game, scores = wsp.identify(ppo_weights, compiled_game_library)
\end{lstlisting}
\end{minipage}\par\smallskip

Algorithms~\ref{alg:compile_splice} and~\ref{alg:zerograd_lora} give the exact end-to-end pseudocode for \texttt{wsp.compile}, \texttt{wsp.splice}, and \textsc{ZeroGrad-LoRA} (\texttt{wsp.compile\_lora}).

\begin{algorithm}[h]
\caption{\texttt{wsp.compile} \& \texttt{wsp.splice} (Python $\to$ Weights \& Parallel Splicing)}
\label{alg:compile_splice}
\begin{algorithmic}[1]
\STATE {\bfseries Input:} Python function $f$ (or rule program $\mathcal{P}$), optional base $L$-layer MLP $f_{\mathrm{base}}$
\STATE {\bfseries Step 1: AST / Rule Lowering (\texttt{wsp.compile})}
\STATE Parse $f$ into AST; allocate orthogonal linear/residual channels for inputs and variables.
\FOR{each statement in AST}
  \STATE Lower affine sums with 0 ReLUs; \texttt{max}/\texttt{abs} with 1--2 ReLUs; comparisons with 2-ReLU hard sigmoid $\phi$.
  \STATE Merge \texttt{if/else} assignments via conditional ReLU gating.
  \STATE (If looped/recursive) Emit looped Transformer layers with spatial, key-matching (\texttt{read\_match}), or masked uniform-$1/N$ heads.
\ENDFOR
\STATE Pack into minimal-width PyTorch \texttt{nn.Sequential} MLP $f_{\mathrm{patch}}$ (or Looped Transformer).
\STATE {\bfseries Step 2: Parallel Splicing (\texttt{wsp.splice}, if $f_{\mathrm{base}}$ given)}
\STATE Pad $f_{\mathrm{patch}}$ from depth $L'$ to $L$ using pass-through lanes ($I_{K_{L'-1}}$ for ReLU; $s\cdot I_{K_{L'-1}}$ for binary $\tanh$).
\FOR{each hidden layer $\ell = 1, \dots, L-1$}
  \STATE Select $K_\ell$ slots $S_\ell$ minimizing outgoing norm $\|W^{(\ell+1)}_{:,i}\|_1$ (automatically picks pruned/dead slots first).
\ENDFOR
\STATE Overwrite rows $S_1$ of $(W^{(1)}, b^{(1)})$ with layer~1 of $f_{\mathrm{patch}}$.
\FOR{each hidden-to-hidden layer $\ell = 2, \dots, L-1$}
  \STATE Write layer $\ell$ of $f_{\mathrm{patch}}$ into block $(S_\ell, S_{\ell-1})$ and overwrite entries $S_\ell$ of $b^{(\ell)}$ (zero on pass-through layers); zero off-diagonal cross-blocks $(S_\ell, S_{\ell-1}^c)$ and $(S_\ell^c, S_{\ell-1})$.
\ENDFOR
\STATE Overwrite columns $S_{L-1}$ of $W^{(L)}$ with $W_{\mathrm{patch}}^{(L')}$ and add $b_{\mathrm{patch}}^{(L')}$ into $b^{(L)}$.
\STATE {\bfseries Return:} Compiled network $f_{\mathrm{patch}}$ or spliced network $f_{\mathrm{spliced}}$ (with exact $\Delta W$).
\end{algorithmic}
\end{algorithm}

\begin{algorithm}[h]
\caption{\textsc{ZeroGrad-LoRA} (\texttt{wsp.compile\_lora} for SwiGLU + RMSNorm LLMs)}
\label{alg:zerograd_lora}
\begin{algorithmic}[1]
\STATE {\bfseries Input:} Pretrained SwiGLU LLM $M$, target layer $\ell$, rules $\{(p_k, t_k)\}_{k=1}^r$, background corpus $\mathcal{B}$, sharpness $\alpha \ge 1$, strength $\beta$, ridge $\lambda$
\STATE Capture RMSNorm'd MLP inputs $\hat{X}_{\mathrm{trig}}$ (at rule endpoints) and $\hat{X}_{\mathrm{bg}}$ (on $\mathcal{B}$) with zero gradients.
\STATE Score each SwiGLU neuron $j \in \{1,\dots,d_{\mathrm{ff}}\}$ by background impact $\mathbb{E}_{x\in\mathcal{B}}[|\mathrm{SiLU}(W_{\mathrm{gate},j}x)(W_{\mathrm{up},j}x)|]\cdot\|W_{\mathrm{down},:,j}\|_2$; pick $r$ quietest slots $S = \{j_1,\dots,j_r\}$.
\STATE Unit-normalize $X = [\hat{X}_{\mathrm{trig}}; \hat{X}_{\mathrm{bg}}]$ and invert $K = X X^\top + \lambda I$ in closed form.
\FOR{$k = 1, \dots, r$}
  \STATE Set target vector $y_k$ ($+1$ on rule $k$, $-1.5$ elsewhere); solve $u_k = \frac{\alpha}{\|\hat{x}_k\|_2} X^\top K^{-1} y_k$.
  \STATE Set $v_k = \hat{x}_k / \|\hat{x}_k\|_2^2$ (for multi-prompt single-slot rules such as \texttt{WMDP-Bio}, set $y_k=+1$ on all trigger prompts and $v_k \propto X^\top K^{-1}\mathbf{1}$) and RMSNorm-rescaled output $w_k \propto W_{\mathrm{lm}}[t_k] \odot \gamma_{\mathrm{final}}$.
  \STATE Pack rank-$r$ LoRA factors overwriting only slot $j_k$: $B_{\mathrm{gate}}[j_k,k]=1$, $A_{\mathrm{gate}}[k,:]=u_k^\top - W_{\mathrm{gate}}[j_k,:]$ (analogously for \texttt{up\_proj}, and transposed $A_{\mathrm{down}}[k,j_k]=1$, $B_{\mathrm{down}}[:,k]=w_k - W_{\mathrm{down}}[:,j_k]$ for \texttt{down\_proj}).
\ENDFOR
\STATE {\bfseries Return:} Standard PEFT rank-$r$ LoRA adapter $(A, B)$ (merge via $W \leftarrow W + BA$).
\end{algorithmic}
\end{algorithm}

\section{Full 26-Model Automated Verification Table}
\label{app:suite}

Table~\ref{tab:full26} shows the full automated verification sweep over all 26 discrete Looped Transformers compiled by \texttt{wsp-compiler}. Every model gets the exact snap margin $\gamma_{\mathrm{snap}}=0.500$, and all 24 halting models stay within $|\Delta h|\le 10^{-42}$ with exact $R/2R/4R$ fixed-point invariance. We also include extra standalone examples in the repository, including 2D connected-component flood fill, exact feedforward controllers for Tic-Tac-Toe (4,097 params, 0 losses) and Pong (31 params), and a supervised RGB Vision MLP $\to$ Frozen Compiled BFS baseline (100\%).

\begin{table*}[t]
  \caption{\textbf{Complete 26-Model Verification Suite.} Every model is compiled deterministically from code (0 LLM weight-writing, 0 SGD) into standard PyTorch Looped Transformers. All 26 models achieve $\gamma_{\mathrm{snap}}=0.500$, and all 24 halting models pass exact $R/2R/4R$ fixed-point invariance (\texttt{Osc.} denotes intentionally non-halting oscillatory dynamics).}
  \label{tab:full26}
  \centering
  \setlength{\tabcolsep}{7pt}
  \begin{tabular}{lrrrrrr}
    \toprule
    \textbf{Compiled Model} & \textbf{$D$} & \textbf{L} & \textbf{Total} & \textbf{Nonzero} & \textbf{Sparsity} & \textbf{$\max|\Delta h|$} \\
    \midrule
    Maze-Hard BFS (D$<$L$<$R$<$U) & 26 & 1 & 11,367 & 1,010 & 91.1\% & $1.0\times 10^{-42}$ \\
    9$\times$9 Sudoku Constraint Prop & 56 & 1 & 32,515 & 1,218 & 96.3\% & $3.3\times 10^{-43}$ \\
    Tower of Hanoi (2L ArgMin) & 30 & 2 & 18,812 & 3,645 & 80.6\% & $2.8\times 10^{-217}$ \\
    Parallel Odd-Even Sort & 31 & 2 & 8,932 & 615 & 93.1\% & Osc. \\
    Horn-SAT Unit Propagation & 14 & 2 & 2,929 & 431 & 85.3\% & $1.1\times 10^{-43}$ \\
    Dyck-1 Balanced Brackets & 20 & 2 & 5,899 & 992 & 83.2\% & $2.2\times 10^{-43}$ \\
    Conway's Game of Life (8H) & 14 & 1 & 3,701 & 514 & 86.1\% & Osc. \\
    1D Running Parity (XOR Scan) & 11 & 1 & 3,349 & 631 & 81.2\% & $3.0\times 10^{-43}$ \\
    Pointer Graph Reachability & 10 & 1 & 925 & 157 & 83.0\% & $1.1\times 10^{-43}$ \\
    \midrule
    Weighted Dijkstra + Trace (5L) & 68 & 5 & 197,004 & 15,768 & 92.0\% & $9.3\times 10^{-43}$ \\
    Monotone Weighted Dijkstra (1L) & 68 & 1 & 23,828 & 753 & 96.8\% & $8.9\times 10^{-43}$ \\
    2D Longest Common Subseq (DP) & 30 & 2 & 8,250 & 651 & 92.1\% & $3.7\times 10^{-43}$ \\
    Arbitrary-Topology Graph BFS (2L) & 53 & 2 & 30,916 & 1,703 & 94.5\% & $2.6\times 10^{-43}$ \\
    \midrule
    6-Queens DFS Backtracking (4L) & 56 & 4 & 69,447 & 5,267 & 92.4\% & $1.5\times 10^{-43}$ \\
    NP-Complete 3-SAT Backtrack & 34 & 3 & 13,970 & 1,049 & 92.5\% & $1.5\times 10^{-43}$ \\
    \midrule
    Regex Compiler \texttt{/a(b|c)*d/} & 24 & 1 & 4,655 & 569 & 87.8\% & $2.2\times 10^{-43}$ \\
    Imperative VM: Fibonacci(7) & 27 & 1 & 16,163 & 2,190 & 86.5\% & $0.0$ \\
    Pure Python: \texttt{abs\_val(x)} & 19 & 1 & 5,913 & 818 & 86.2\% & $0.0$ \\
    Pure Python: \texttt{popcount(x)} & 35 & 1 & 23,573 & 2,488 & 89.4\% & $0.0$ \\
    Pure Python: \texttt{xor\_checksum} & 49 & 1 & 18,844 & 985 & 94.8\% & $2.2\times 10^{-43}$ \\
    Pure Python: \texttt{binary\_search} & 65 & 1 & 56,248 & 3,176 & 94.4\% & $3.0\times 10^{-43}$ \\
    Pure Python: \texttt{bubble\_sort} & 68 & 1 & 67,733 & 3,631 & 94.6\% & $2.2\times 10^{-43}$ \\
    Pure Python: \texttt{transpose\_4x4} & 58 & 1 & 76,680 & 6,302 & 91.8\% & $3.0\times 10^{-43}$ \\
    Pure Python: \texttt{sum\_to(n)} (Rec) & 52 & 1 & 166,891 & 14,193 & 91.5\% & $0.0$ \\
    Pure Python: \texttt{fib\_rec(n)} (Tree) & 104 & 1 & 807,465 & 36,689 & 95.5\% & $0.0$ \\
    Universal RISC CPU (Prog=Tokens) & 60 & 3 & 117,638 & 7,782 & 93.4\% & $3.0\times 10^{-43}$ \\
    \bottomrule
  \end{tabular}
\end{table*}

\end{document}